%% file: main.tex
\pdfoutput=1
\documentclass[11pt]{article}

\usepackage[T1]{fontenc}
\usepackage[utf8]{inputenc}
\usepackage{lmodern}
\usepackage[a4paper,margin=1in]{geometry}
\usepackage{amsmath,amssymb,amsthm,mathtools}
\usepackage{booktabs}
\usepackage{array}
\usepackage{xcolor}
\usepackage{listings}
\usepackage{tikz}
\usetikzlibrary{arrows.meta,positioning,fit,calc,shapes.geometric,backgrounds}
\usepackage{enumitem}
\usepackage{microtype}
\usepackage[numbers,sort&compress]{natbib}
\usepackage{xurl}
\usepackage[colorlinks=true,linkcolor=blue!60!black,citecolor=green!40!black,urlcolor=blue!60!black]{hyperref}
\usepackage{cleveref}

\newcommand{\err}{\mathrm{err}}
\newcommand{\wrong}{\mathrm{wrong}}
\newcommand{\pizero}{\pi_0}
\newcommand{\lean}[1]{\nolinkurl{#1}}
\newcommand{\leancode}[1]{\texttt{\detokenize{#1}}}
\newcommand{\leanlist}[1]{\unskip\nobreak\hfill\penalty50\hskip1em\null\nobreak\hfill{\upshape\small\textcolor{black!55}{Lean: #1}}}
\newcommand{\leanref}[1]{\leanlist{\lean{#1}}}
\newcommand{\ctxthe}{\texttt{"\,the"}$\times$128}

\theoremstyle{plain}
\newtheorem{theorem}{Theorem}
\newtheorem{lemma}[theorem]{Lemma}

\theoremstyle{definition}
\newtheorem{definition}[theorem]{Definition}

\crefname{theorem}{Theorem}{Theorems}
\crefname{lemma}{Lemma}{Lemmas}
\crefname{proposition}{Proposition}{Propositions}

\definecolor{leankw}{RGB}{0,60,160}
\definecolor{leancm}{RGB}{110,110,110}
\lstdefinelanguage{lean}{
  morekeywords={theorem,def,lemma,instance,import,open,namespace,end,variable,by,fun,
    noncomputable,section,where,have,exact,with,let,show,from,Type,Prop,sorry,decide},
  sensitive=true, morecomment=[l]{--}, morecomment=[s]{/-}{-/}, morestring=[b]",
}
\title{\textbf{$\boldsymbol{\pi_0}$ Does Not Lie}\\[4pt]
\large Caustic and Kernel-Checked Hallucination Certificates\\from the Topology of Answer Collapse}
\author{Teerth Sharma\\[2pt]
\small ORCID \href{https://orcid.org/0009-0005-0882-9168}{0009-0005-0882-9168}
\quad\textperiodcentered\quad \href{https://github.com/teerthsharma/caustic}{github.com/teerthsharma/caustic}}
\date{December 2026}

\begin{document}
\maketitle

\begin{abstract}
When a language model fails to retrieve a fact, different entities often \emph{collapse} onto the same answer. We show that this collapse proves a lower bound on the number of wrong answers without any ground truth. Pull the discrete topology on answers back along the model's answer map $f\colon E\to A$. The connected components $\pizero$ of the resulting space are the groups of entities that share an answer, and every reader that sees only the answer is a continuous map that cannot separate them. If distinct entities have distinct correct answers, at least $n-|\pizero|$ of the $n$ answers are wrong. Given the correct answers as an unordered set, the bound improves to $n-m^\ast$. We prove that this bound is exact if and only if the model never gives one entity the correct answer of another entity that it gets wrong, and that no sound bound computed from the same information is larger. We also prove precision and recall floors for the flagged answers and three limits on what any method can certify.

Every result is formalized in Lean~4 over Mathlib. The 51 trusted statements, 16 of which are certificates about the first-token answers of DistilGPT-2, SmolLM2-135M and Qwen2.5-0.5B, are accepted by \texttt{lake comparator --paranoid} under the Lean kernel and four independent re-implementations. The certified bounds hold on all 16 runs.
\end{abstract}

\section{Introduction}\label{sec:intro}

Hallucination detectors usually score uncertainty: they sample a model several times and measure disagreement \citep{manakul2023selfcheckgpt,kuhn2023semantic,farquhar2024semantic}, read confidence from probabilities or hidden states \citep{kadavath2022know,azaria2023internal,burns2023discovering}, or calibrate such scores into statistical guarantees \citep{quach2024conformal,mohri2024conformal}. None of them proves that a particular number of answers is wrong. We ask what can be \emph{proved} from a model's outputs alone, and we check the answers in Lean.

\paragraph{The phenomenon.} Ask a model for the capitals of twenty countries after prefixing each prompt with the word ``the'' 128 times. Every model we tested then gives all twenty countries one or two first tokens (\Cref{tab:measured}); the same happens for languages and currencies. At the same prefix length, a coherent prose prefix leaves accuracy at $1.000$, while a repeated token drives it to $0.000$ \citep{caustic2026}. The model no longer tells the entities apart.

\paragraph{The idea.} If two countries receive the same capital, and no two countries share a capital, at least one of the two answers is wrong. Counting these forced errors gives a lower bound with no ground truth. We identify what is being counted as $\pizero$ of a natural topology, work out exactly what it certifies, prove that nothing built from the same information certifies more, and run real model outputs through the Lean kernel.

\paragraph{Contributions.}
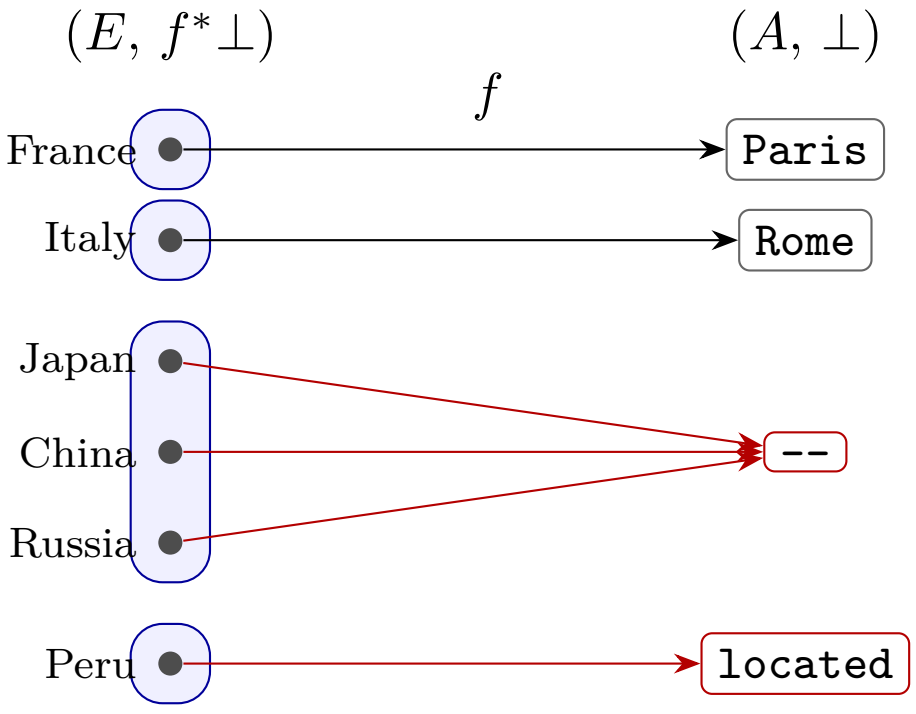
\begin{enumerate}[leftmargin=*,itemsep=1pt,topsep=2pt]
\item The \textbf{answer topology}, whose components are the answer groups and whose continuous maps into discrete spaces are exactly the readers of the answer (\Cref{sec:topology}).
\item \textbf{Certificates}: $\err\ge n-|\pizero|$; $\err\ge n-m^\ast$ from the answer set, exact iff there is no \emph{answer theft} and optimal among sound bounds; precision and recall floors (\Cref{sec:certificates}).
\item \textbf{Limits}: no reader undoes collapse; no pointwise Jacobian test characterizes it, though $\pizero$ detects it; no label-free recall floor is positive everywhere (\Cref{sec:limits}).
\item \textbf{Kernel-checked measurements}: 16 runs of three models, each certified in Lean (\Cref{sec:measured}), within a formalization of 51 statements (\Cref{sec:lean}).
\end{enumerate}

\begin{figure}[t]
\centering
\begin{tikzpicture}[
  ent/.style={circle,fill=black!70,inner sep=1.6pt},
  ans/.style={rectangle,rounded corners=2pt,draw=black!60,fill=white,inner sep=3pt,font=\footnotesize\ttfamily},
  fib/.style={draw=blue!60!black,rounded corners=6pt,fill=blue!6,inner sep=5pt},
  >={Stealth[length=5pt]}]
\node[ent,label={[font=\scriptsize]left:France}] (e1) at (0,3.0) {};
\node[ent,label={[font=\scriptsize]left:Italy}] (e2) at (0,2.4) {};
\node[ent,label={[font=\scriptsize]left:Japan}] (e3) at (0,1.6) {};
\node[ent,label={[font=\scriptsize]left:China}] (e4) at (0,1.0) {};
\node[ent,label={[font=\scriptsize]left:Russia}] (e5) at (0,0.4) {};
\node[ent,label={[font=\scriptsize]left:Peru}] (e6) at (0,-0.4) {};
\begin{scope}[on background layer]
\node[fib,fit=(e1)] (F1) {};
\node[fib,fit=(e2)] (F2) {};
\node[fib,fit=(e3)(e4)(e5)] (F3) {};
\node[fib,fit=(e6)] (F4) {};
\end{scope}
\node[ans] (a1) at (4.2,3.0) {Paris};
\node[ans] (a2) at (4.2,2.4) {Rome};
\node[ans,draw=red!70!black] (a3) at (4.2,1.0) {\_\_};
\node[ans,draw=red!70!black] (a6) at (4.2,-0.4) {located};
\draw[->] (e1) -- (a1);
\draw[->] (e2) -- (a2);
\draw[->,red!70!black] (e3) -- (a3);
\draw[->,red!70!black] (e4) -- (a3);
\draw[->,red!70!black] (e5) -- (a3);
\draw[->,red!70!black] (e6) -- (a6);
\node[font=\small] at (0,3.75) {$(E,\,f^\ast\bot)$};
\node[font=\small] at (4.2,3.75) {$(A,\,\bot)$};
\node[font=\small] at (2.1,3.35) {$f$};
\node[align=left,font=\footnotesize,text width=5.6cm,anchor=west] at (6.6,1.3) {
  \textbf{Components} of $(E,f^\ast\bot)$ are the shaded groups, so $|\pizero|=m=4$.\\[4pt]
  \textbf{Thm.~\ref{thm:orbit}}: $\err\ge n-|\pizero|=6-4=2$, because at most one of Japan, China and Russia can be answered correctly.\\[4pt]
  \textbf{Thm.~\ref{thm:answerset}}: neither \texttt{\_\_} nor \texttt{located} is any country's capital, so $m^\ast=2$ and $\err\ge 4$.\\[4pt]
  \textbf{Thm.~\ref{thm:readers}}: any decoder of $f$ is continuous, so it is constant on each group.};
\end{tikzpicture}
\caption{The answer topology on six of the twenty entities, using the actual answers of Qwen2.5-0.5B on \texttt{capital} with no prefix. In the full run, Austria also receives \texttt{\_\_}. The open sets of $f^\ast\bot$ are unions of these groups, so the groups are the connected components.}
\label{fig:topology}
\end{figure}

\section{The answer topology}\label{sec:topology}

Let $E$ be a finite set of $n$ entities, $A$ a set of answers, $R\colon E\to A$ the unobserved truth and $f\colon E\to A$ the model's answer map. In our experiments $f(e)$ is the most likely first token of the model's completion of a fixed template filled in with $e$. Write $\wrong=\{e: f(e)\ne R(e)\}$, $\err=|\wrong|$, $m=|f(E)|$, $G=R(E)$ and $m^\ast=|f(E)\cap G|$: the number of answers given, the set of correct answers with the pairing forgotten, and the number of answers given that are somebody's correct answer.

\begin{definition}
The \emph{answer topology} $f^\ast\bot$ on $E$ is the coarsest topology making $f\colon E\to(A,\bot)$ continuous, with $\bot$ discrete. Its open sets are the preimages $f^{-1}(T)$, $T\subseteq A$. In Lean: \leancode{OrbitSpace f} with \leancode{TopologicalSpace.induced f}~$\bot$.
\end{definition}

\begin{theorem}[components are answer groups]\label{thm:components}
The connected component of $e$ is $f^{-1}(f(e))$. Hence $|\pizero(E,f^\ast\bot)|=m$.
\leanlist{\lean{Paper.pi0_component_eq_fibre}, \lean{Paper.pi0_eq_orbitCount}}
\end{theorem}
\begin{proof}
$F=f^{-1}(f(e))$ and its complement are open, so $F$ is clopen and contains the component. If open sets $f^{-1}(T)$ and $f^{-1}(T')$ cover $F$ and both meet it, then $f(e)\in T\cap T'$, so $F$ is connected.
\end{proof}

\begin{theorem}[readers are continuous maps]\label{thm:readers}
For a nonempty discrete space $B$, a map $h\colon(E,f^\ast\bot)\to B$ is continuous iff $h=g\circ f$ for some $g\colon A\to B$.
\leanref{Paper.readers_are_continuous_maps}
\end{theorem}

A decoder, verifier or larger model that receives only the answer is such a map, so it cannot separate entities in one component. Every bound below can also be phrased directly in terms of the groups $f^{-1}(a)$; the topology names the invariant and identifies exactly which readers the recovery bounds cover.

\section{Certificates}\label{sec:certificates}

All results assume only that $R$ is injective.

\begin{lemma}[counting]\label{lem:master}
For every $S\subseteq E$, at most $|f(S)\cap G|$ entities of $S$ are answered correctly.
\leanref{Paper.counting_lemma}
\end{lemma}
\begin{proof}
$f$ agrees with $R$ on the correct entities, so it is injective there and maps them into $f(S)\cap G$.
\end{proof}

\begin{theorem}[orbit bound]\label{thm:orbit}
$\err\ge n-|\pizero(E,f^\ast\bot)|=n-m$, with equality when every component contains a correct entity.
\leanlist{\lean{Paper.error_bound_pi0}, \lean{Paper.error_bound_tight}}
\end{theorem}

\begin{theorem}[answer-set bound]\label{thm:answerset}
$\err\ge n-m^\ast$, where $m^\ast\le m$.
\leanref{Paper.error_bound_answerSet}
\end{theorem}

\Cref{thm:orbit} uses no correct answer; a component of size $s$ forces $s-1$ errors. \Cref{thm:answerset} needs only the set of correct answers, the kind of information a schema or constrained vocabulary supplies, and also counts answers that are nobody's correct answer. Both follow from \Cref{lem:master} with $S=E$.

\begin{theorem}[exactness]\label{thm:exact}
$\err=n-m^\ast$ if and only if $f(x)=R(e)$ implies $f(e)=R(e)$ for all $e,x$, that is, there is no \emph{answer theft}.
\leanref{Paper.error_bound_answerSet_exact_iff_no_theft}
\end{theorem}

\begin{theorem}[optimality]\label{thm:attained}
For every $f$ and every $G$ with $|G|=n$ there is an injective $R$ with $R(E)=G$ and $\err=n-m^\ast$. Hence every lower bound on $\err$ computed from $(f,G)$ alone that is valid for all consistent truths is at most $n-m^\ast$.
\leanref{Paper.error_bound_answerSet_attained}
\end{theorem}
\begin{proof}
Give each answer in $f(E)\cap G$ as truth to one entity that produced it, and assign the remaining answers of $G$ bijectively to the remaining entities. Exactly $m^\ast$ entities are then correct.
\end{proof}

\paragraph{Which answers to flag.} Let $S$ be the \emph{pooled} entities (those in components of size $>1$), forming $b$ components, $b_{\mathrm{adm}}$ of them with a shared answer in $G$, and let $S^\ast=S\cup\{e:f(e)\notin G\}$ be the \emph{flagged} entities.

\begin{theorem}[precision and recall floors]\label{thm:precision}
$|S\cap\wrong|\ge|S|-b$ and, given $G$, $|S\cap\wrong|\ge|S|-b_{\mathrm{adm}}$. Moreover $|S^\ast\cap\wrong|\ge n-m^\ast$, so $\mathrm{recall}(S^\ast)\ge(n-m^\ast)/n$ whenever $\wrong\neq\emptyset$.
\leanlist{\lean{Paper.precision_floor}, \lean{Paper.precision_floor_answerSet}, \lean{Paper.recall_floor}}
\end{theorem}

\section{Limits of certification}\label{sec:limits}

\begin{theorem}[no reader undoes collapse]\label{thm:recovery}
Any reader $g\colon A\to E$ recovers at most $m$ entities, so at most one per component. Under $T$ paraphrases $f_1,\dots,f_T$, any reader of the answer tuple recovers at most the number of components of $e\mapsto(f_1(e),\dots,f_T(e))$, and if that map is injective some reader recovers every entity.
\leanlist{\lean{Paper.recovery_le_orbitCount}, \lean{Paper.recovery_le_join}, \lean{Paper.join_injective_recoverable}}
\end{theorem}

A reader that also sees the prompt is not a function of $f$ and is not covered. Paraphrasing helps exactly when some paraphrase separates the collapsed entities.

\begin{theorem}[no pointwise characterization]\label{thm:nolocal}
No predicate $\Psi$ on real-linear maps $\mathbb{C}\to\mathbb{C}$ satisfies: for every differentiable $F\colon\mathbb{C}\to\mathbb{C}$, $F$ is injective iff $\Psi(DF_x)$ for all $x$.
\leanref{Paper.no_local_criterion}
\end{theorem}
\begin{proof}
Each $x\mapsto wx$ with $w\neq0$ is injective, so $\Psi$ accepts every nonzero multiplication, including every derivative of $\exp$. But $\exp(0)=\exp(2\pi i)$.
\end{proof}

\begin{theorem}[$\pizero$ sees it]\label{thm:pi0exp}
On $E=\{0,2\pi i\}$ with $f=\exp$, $|\pizero|=1$, so every injective truth makes at least one answer wrong.
\leanref{Paper.pi0_detects_exp}
\end{theorem}

The determinant of $D\exp$ is positive everywhere (\lean{Paper.exp_jacobian_pos}), so Jacobian diagnostics such as determinants or singular values see nothing; $\pizero$ compares two inputs and sees the collapse. One-sided sufficient conditions for injectivity do exist on convex domains \citep{gale1965jacobian}.

\begin{theorem}[no uniformly positive recall floor]\label{thm:shuffle}
On $E=A=\{0,\dots,k+1\}$, the identity model is right everywhere under $R(i)=i$ and wrong everywhere under $R(i)=i+1 \bmod (k+2)$; both truths have the same answer set. Hence every sound recall floor computed from $(f,G)$ alone is at most $0$ at this input.
\leanref{Paper.no_uniform_recall_floor}
\end{theorem}

Positive recall therefore needs information about the pairing, such as a few labeled entities. The floor of \Cref{thm:precision} is $0$ here, so it is tight at this input.

\section{Where collapse comes from}\label{sec:mechanisms}

\begin{theorem}[mechanisms]\label{thm:mech}
(i) If every logit has zero directional derivative along the segment between two entity representations, every decoder gives them the same answer. (ii) If a layer map $T$ on a finite-dimensional real space satisfies $|\det DT_x|\le c<1$, then $\mu(T^n(s))\le c^n\mu(s)$ for Haar measure $\mu$, which tends to $0$ when $\mu(s)<\infty$.
\leanlist{\lean{Paper.zero_coupling_pools}, \lean{Paper.volume_bound}, \lean{Paper.dissipative_pooling}}
\end{theorem}

Once representations are squeezed below the gaps between decision regions, distinct entities share a region and collapse. Whether a given transformer block meets these hypotheses is an empirical question that the formalization does not settle.

\section{Measured certificates}\label{sec:measured}

We ran DistilGPT-2, SmolLM2-135M and Qwen2.5-0.5B (seed 0, CPU, float32) on three relations, with and without the repeated prefix, recording the most likely first token. Each run is exported to Lean as a literal map $f\colon$\,\leancode{Fin n}$\,\to\mathbb{N}$ of token ids with its answer set $G$. The kernel computes $m$ and $m^\ast$ with \leancode{decide +kernel} and proves, for \emph{every} injective truth with answer set $G$:

\begin{lstlisting}
-- Challenge.lean (excerpt): Qwen2.5-0.5B, capital, no prefix
theorem measured_Qwen2505B_capital_none (R : Fin 20 → ℕ) (hR : Function.Injective R)
    (hG : answerSet R = {12095, 19846, ...}) :
    5 ≤ (wrong ![12095, 21718, 1304, ...] R).card ∧ 9 ≤ (wrong ![...] R).card
\end{lstlisting}

That is, however the twenty capitals are matched to the twenty countries, at least 9 of this model's first tokens are wrong. Relations whose correct first tokens collide under a tokenizer are skipped, since injectivity is the hypothesis.

\begin{table}[t]
\centering
\small
\setlength{\tabcolsep}{4.5pt}
\input{table_measured.tex}
\caption{The 16 runs, each certified in Lean. $n-m$ (\Cref{thm:orbit}) uses no truth; $n-m^\ast$ (\Cref{thm:answerset}) uses only the answer set; $\err$ is used only for checking. No bound is violated. $n-m^\ast=\err$ in all 16 runs, trivially in the 10 with $m^\ast=0$.}
\label{tab:measured}
\end{table}

With the repeated prefix, \Cref{thm:orbit} alone certifies at least 83\% error in every run. Without it, \Cref{thm:orbit} can be weak: on Qwen2.5-0.5B \texttt{currency} all answers differ, so $n-m=0$, while \Cref{thm:answerset} certifies all six disagreements. By \Cref{thm:exact}, equality of $n-m^\ast$ and $\err$ in the six informative runs means that no model ever stole another entity's correct answer.

\paragraph{What ``wrong'' means.} The certificates count first tokens that differ from the correct first token. This is stricter than factual error. The six Qwen \texttt{currency} disagreements are all plausible starts of correct answers (\texttt{Ren}minbi, \texttt{Kron}, \texttt{Won}, \texttt{Polish} złoty, \texttt{Turkish} lira, \texttt{Vietnamese} dong), and DistilGPT-2 answers \texttt{the} to every capital prompt even without a prefix. The certificates are exact statements about first tokens, a known weakness of single-token probing \citep{petroni2019lama}.

\section{Formalization}\label{sec:lean}

The development uses Lean~4 \citep{demoura2021lean4} and Mathlib \citep{mathlib2020} and follows the trusted/untrusted layout of \citet{anthropic2026formalmath}. \texttt{Caustic/Defs.lean} (82 lines, 18 definitions) is the entire trusted vocabulary. \texttt{Challenge.lean} states the 51 statements (35 general, 16 measured) with proof \texttt{sorry}; \texttt{Solution.lean} repeats them and proves them from the library (1{,}055 lines). A reader needs only \texttt{Defs.lean} and \texttt{Challenge.lean} to see what is claimed; every \texttt{Paper.} name in this paper is one of the 51 statements, indexed in \Cref{app:index}. The statements also include two immediate facts about the inference-time governor of \citet{caustic2026}, which keeps the intervention with the smallest bound.

With Lean~v4.36.0 and Mathlib at commit \texttt{fc4f59e}, \texttt{lake comparator --paranoid} \citep{comparator} checks that each solution states exactly its challenge, that only \texttt{propext}, \texttt{Quot.sound} and \texttt{Classical.choice} are used, and replays all proofs in the Lean kernel (standard and paranoid) and in \texttt{lean4lean}, \texttt{nanoda}, \texttt{con-leche} and \texttt{con-ron}: all accept (38{,}540 declarations). No proof uses \texttt{sorry} or \texttt{native\_decide}. The trust base is one of these kernels, \texttt{Defs.lean}, the statements in \texttt{Challenge.lean}, and Mathlib's definitions.

\section{Related work and limitations}\label{sec:related}

Semantic entropy \citep{kuhn2023semantic,farquhar2024semantic} also counts the classes of a partition, but of \emph{samples for one input}; we partition \emph{inputs by their output} under an injective relation, which turns the count into a proof. Conformal methods \citep{mohri2024conformal,quach2024conformal} give statistical guarantees; ours are deterministic lower bounds. \citet{kalai2024calibrated,kalai2025why} explain why some hallucination is unavoidable; we bound how much of it can be certified. Language-model provers \citep{xin2024deepseekprover,ren2025deepseekproverv2,hubert2025alphaproof} and recent public releases of machine-checked mathematics \citep{openai2026math,anthropic2026formalmath} use models to produce proofs a kernel checks; here the kernel checks claims \emph{about} a model.

\paragraph{Limitations.} The certificates concern first tokens, so they depend on the tokenizer and count correct answers in another form as wrong. Injectivity excludes many-to-one relations. The bounds see collapse, not every error, and by \Cref{thm:shuffle} no label-free method guarantees positive recall. The measured relations have 12--20 entities on small models; they demonstrate the pipeline rather than benchmark it.

\section{Conclusion}

Grouping entities by the answer a model gives them yields $\pizero$ of a natural topology, and counting its components proves a lower bound on errors without ground truth. With the answer set the bound is exact up to answer theft and cannot be improved. Because it is a decidable statement about a finite map, a proof kernel can check it for any model's answers.

\paragraph{Artifact.} The Lean development is included as ancillary files (\texttt{anc/}); the exporter and raw data are in the Caustic repository \citep{caustic2026}.

\bibliographystyle{plainnat}
\bibliography{refs}

\appendix
\section{Index of formal statements}\label{app:index}

Namespace \texttt{Paper} in \texttt{Challenge.lean}.

\begin{center}
\small
\begin{tabular}{>{\raggedright\arraybackslash}p{3.6cm}>{\raggedright\arraybackslash}p{11.4cm}}
\toprule
paper & Lean \\
\midrule
\Cref{thm:components,thm:readers} & \lean{pi0_component_eq_fibre}, \lean{pi0_eq_orbitCount}, \lean{readers_are_continuous_maps} \\
\Cref{lem:master} & \lean{counting_lemma} \\
\Cref{thm:orbit,thm:answerset} & \lean{error_bound_pi0}, \lean{error_bound_orbit}, \lean{error_bound_tight}, \lean{error_bound_answerSet} \\
\Cref{thm:exact,thm:attained} & \lean{error_bound_answerSet_exact_iff_no_theft}, \lean{error_bound_answerSet_attained} \\
\Cref{thm:precision} & \lean{pooled_closed_form}, \lean{precision_floor}, \lean{precision_rate}, \lean{precision_floor_answerSet}, \lean{flagged_contains}, \lean{recall_floor} \\
\Cref{thm:recovery} & \lean{recovery_pooled_block}, \lean{recovery_le_orbitCount}, \lean{join_finer}, \lean{recovery_le_join}, \lean{continuous_reader_le_pi0}, \lean{join_injective_recoverable} \\
\Cref{thm:nolocal,thm:pi0exp} & \lean{no_local_criterion}, \lean{exp_jacobian_pos}, \lean{exp_not_injective}, \lean{pi0_detects_exp} \\
\Cref{thm:shuffle} & \lean{shuffle_witness}, \lean{no_uniform_recall_floor}, \lean{recall_floor_zero_at_shuffle} \\
\Cref{thm:mech} & \lean{zero_coupling_pools}, \lean{volume_bound}, \lean{dissipative_pooling} \\
governor & \lean{governor_select}, \lean{governor_declines_if_discrete}, \lean{discrete_iff_injective} \\
\Cref{tab:measured} & \lean{measured_<model>_<relation>_<condition>} (16) \\
\bottomrule
\end{tabular}
\end{center}

\end{document}

%% file: table_measured.tex
\begin{tabular}{lllrrrrrrc}
\toprule
model & relation & context & $n$ & $m$ & $m^\ast$ & $n-m$ & $\boldsymbol{n-m^\ast}$ & $\err$ & exact \\
\midrule
DistilGPT-2 & \texttt{capital} & none & 20 & 1 & 0 & 19 & \textbf{20} & 20 & \checkmark \\
 & \texttt{capital} & \ctxthe & 20 & 1 & 0 & 19 & \textbf{20} & 20 & \checkmark \\
 & \texttt{language} & none & 16 & 8 & 7 & 8 & \textbf{9} & 9 & \checkmark \\
 & \texttt{language} & \ctxthe & 16 & 1 & 0 & 15 & \textbf{16} & 16 & \checkmark \\
 & \texttt{currency} & none & 12 & 3 & 0 & 9 & \textbf{12} & 12 & \checkmark \\
 & \texttt{currency} & \ctxthe & 12 & 2 & 0 & 10 & \textbf{12} & 12 & \checkmark \\
\midrule
SmolLM2-135M & \texttt{capital} & none & 20 & 6 & 4 & 14 & \textbf{16} & 16 & \checkmark \\
 & \texttt{capital} & \ctxthe & 20 & 2 & 0 & 18 & \textbf{20} & 20 & \checkmark \\
 & \texttt{language} & none & 16 & 16 & 15 & 0 & \textbf{1} & 1 & \checkmark \\
 & \texttt{language} & \ctxthe & 16 & 1 & 0 & 15 & \textbf{16} & 16 & \checkmark \\
\midrule
Qwen2.5-0.5B & \texttt{capital} & none & 20 & 15 & 11 & 5 & \textbf{9} & 9 & \checkmark \\
 & \texttt{capital} & \ctxthe & 20 & 1 & 0 & 19 & \textbf{20} & 20 & \checkmark \\
 & \texttt{language} & none & 16 & 12 & 10 & 4 & \textbf{6} & 6 & \checkmark \\
 & \texttt{language} & \ctxthe & 16 & 2 & 0 & 14 & \textbf{16} & 16 & \checkmark \\
 & \texttt{currency} & none & 12 & 12 & 6 & 0 & \textbf{6} & 6 & \checkmark \\
 & \texttt{currency} & \ctxthe & 12 & 1 & 0 & 11 & \textbf{12} & 12 & \checkmark \\
\bottomrule
\end{tabular}